\documentclass[11pt,a4paper]{article}

\usepackage[margin=2.3cm]{geometry}
\usepackage[utf8]{inputenc}
\usepackage[T1]{fontenc}
\usepackage{lmodern}
\usepackage{microtype}
\usepackage{amsmath,amssymb}
\usepackage{graphicx}
\usepackage{booktabs}
\usepackage{array}
\usepackage{xcolor}
\usepackage[round,authoryear]{natbib}
\usepackage{xurl}
\usepackage[colorlinks=true,linkcolor=blue!55!black,citecolor=blue!55!black,urlcolor=blue!55!black]{hyperref}
\title{\textbf{Parallel Ledgers and Damaged Signs in a Digital Khipu Corpus:\\ Detecting Inter-Museum Paired Khipus and Dark-Dye Breakage Bias Across 711 Records}}

\author{
  Maria Contreras\thanks{Independent Researcher; Disentangle Lab. ORCID: \url{https://orcid.org/0009-0003-0749-4971}. Correspondence: \texttt{mariacontrerasdsg@gmail.com}. Code, regression tests, run manifests, and derived tables archived at \url{https://github.com/Disentangle-Lab/khipu-semantic-alignment} (release \texttt{v1.0.9}; Zenodo Concept DOI: \url{https://doi.org/10.5281/zenodo.24610674}).}
}

\date{December 2026}

\begin{document}
\maketitle

\begin{abstract}
Inka knotted-cord records (\emph{khipus}) are studied both as accounting devices and as a candidate non-alphabetic notation. Corpus-based work on such a notation depends on two things examined here: finding parallel passages across separate physical objects, and understanding how material damage turns signs into missing or misleading entries in digital transcriptions. This is an explicitly \textbf{exploratory} study (\texttt{v1.0.9}) of the Open Khipu Repository (OKR v2.1.0; 619 specimens) and the Khipu Field Guide (KFG; 711 cord-level staging workbooks, written 2026-09-08). First, we treat each khipu as a token sequence of decoded cord values and run an order-invariant, unrestricted-lag Smith--Waterman sweep over the $405$ eligible KFG khipus ($9{,}114$ candidate pairs; $0$ parse failures; SHA-256 workbook manifest archived), calibrated against $N = 1{,}000$ structured column-and-block null corpora. The sweep returns $18$ hits in $12$ connected-component families ($P(n_{\mathrm{hits}} \ge 18) \le 0.0010$, Clopper--Pearson $95\%$ CI $[0.00000, 0.00368]$; expected overall FDR $\approx 5.6\%$). Among Tier~A hits ($p_{\mathrm{FWER}} \le 0.002$ against both filtered and unfiltered nulls), it recovers a published Lima--G{\"o}teborg pair (\path{KH0049/AS038} $\leftrightarrow$ \path{KH0362/UR122}, $SW = 101$; \citealt{thompson2024numerical}) and flags two candidate families not marked as duplicates ($k = 0/1{,}000$, $p_{\mathrm{FWER}} \le 0.0010$): (i) a three-piece Berlin set (\texttt{KH0192}/\texttt{V~A~42518} $\leftrightarrow$ \texttt{KH0470}/\texttt{V~A~63038(B)}, $SW = 226$, $88/104$ cells, $r = 0.982$, plus \texttt{KH0469}/\texttt{V~A~63038(A)}, $SW = 99$, $73/105$ cells, $r = 0.945$), in which both smaller cotton khipus insert $21/21$ unknotted dark-brown (\texttt{KB}) divider cords; and (ii) a Paris--Lima pair (\texttt{KH0097}/\texttt{AS084}, Quai Branly \texttt{71.1930.19.470} $\leftrightarrow$ \texttt{KH0586}/\texttt{HP055}, \texttt{MNAAHP 29934}, $SW = 431$; $122/143 = 85.3\%$ raw, $129/140 = 92.1\%$ among cords intact in both, $130/140 = 92.9\%$ after verifying an apparent printed decimal-register typo on \texttt{p114} in \citealt{pereyra2011mnaahp}). Second, in $36{,}992$ level-1 pendants ($600$ OKR khipus; $36{,}990$ across $598$ non-singleton khipus in fixed-effects models), khipu fixed effects with cluster-robust errors show a $+24.35\text{ pp}$ breakage excess on \texttt{KB} dark-brown cords ($p = 1.72 \times 10^{-18}$; wild cluster bootstrap $B = 2{,}000$, $p_{\mathrm{WCB}} \le 0.0005$; khipu-FE logit $\mathrm{OR} = 6.16$; exact Mantel--Haenszel $\mathrm{OR} = 5.25$). The excess survives deduplication ($+23.65\text{ pp}$) and leave-one-khipu/site/cataloger-out checks, is concentrated in cotton ($+21.73\text{ pp}$) and is inconclusive in camelid fiber ($+4.60\text{ pp}$, $p_{\mathrm{WCB}} = 0.550$). Apparent zero-value (\texttt{val = 0}) enrichment in dark cords ($+11.60\text{ pp}$, $p = 3.18 \times 10^{-9}$) falls to $+2.45\text{ pp}$ ($p = 0.076$) among intact cords, and subsidiary attachment height (\texttt{ATTACH\_POS}) shows no breakage protection ($-0.48\text{ pp}$, $p = 0.897$). Observational data cannot rule out reverse causality without pXRF/FTIR spectroscopy, but the pattern is consistent with iron-mordant dye hydrolysis \citep{milillo2023heritage} and suggests that broken dark cords should be treated as missing tokens rather than intentional zeros.
\end{abstract}

\section{Introduction}

Inka \emph{khipus}---knotted cotton and camelid-fiber cord devices---served as a primary accounting and administrative recording medium of Tawantinsuyu \citep{ascher1981code,urton2003signs,brokaw2010history,urton2017inka}. Because khipus are also studied as a candidate non-alphabetic notation, a corpus of digitized specimens can be approached with methods familiar from computational linguistics: sequences of signs, parallel passages, and damaged or missing tokens. We use these terms as methodological analogies only; we make no claim that khipus encode spoken language.

Pairs of khipus carrying closely parallel numerical sequences on separate physical objects are among the best-documented regularities in the literature, described for Puruchuco \citep{urton2005khipu}, Inkawasi \citep{urton2015accounting}, the Santa Valley \citep{medrano2018toward}, and, most recently, between museum collections in Lima and G{\"o}teborg \citep{thompson2024numerical}. With the expansion of the Open Khipu Repository (OKR v2.1.0; \citealt{okr2025v210}) and the Khipu Field Guide (KFG; \citealt{khosla2024kfg,medrano2024how}) to $711$ cord-level digital workbooks, a systematic search for inter-museum correspondences is feasible, provided that corpus-wide multiplicity, repetitive column structure, and duplicate catalog records are controlled.

A second problem concerns the corpus itself. Heritage-science analyses report that dark-brown and black Andean khipu threads dyed with tannin-rich iron mordants undergo accelerated oxidative and acid hydrolysis \citep{milillo2023heritage}. If dark cords break disproportionately at corpus scale, physical knot loss could censor numeric values toward \texttt{val = 0}, so that a missing sign is recorded as an intended zero---the digital analogue of mistaking a lacuna for a blank. Recent work on primary-cord geometry also asks whether proximal subsidiary attachment near the primary cord offers protection against breakage \citep{fitzpatrick2025primary}.

This report addresses both questions with an explicitly \textbf{exploratory}, reproducible pipeline archived in release \texttt{v1.0.9}: (1) a symmetric, unrestricted-lag sequence sweep across the $405$ eligible KFG khipus, calibrated against $N = 1{,}000$ structured column-and-block null corpora and followed by cord-by-cord audits of the two Tier~A candidate families not flagged as duplicates (Berlin and Paris--Lima); and (2) multivariable khipu fixed-effects, wild cluster bootstrap, conditional/FE logit, and sensitivity analyses of dark-dye (\texttt{KB}) breakage, zero-value censoring, and subsidiary attachment height (\texttt{ATTACH\_POS}) across OKR v2.1.0 and out-of-sample KFG workbooks.

\section{Data and Methods}

\subsection{Corpora and Eligibility Accounting}
We draw on two complementary digital repositories: (i) \textbf{OKR v2.1.0} (\texttt{khipu.db}, Zenodo DOI \path{10.5281/zenodo.18025748}; $619$ khipus, $36{,}992$ level-1 pendants across $600$ khipus---$36{,}990$ across $598$ khipus after dropping $2$ single-pendant singletons with zero within-khipu variance in fixed-effects models---and $12{,}979$ level-2 subsidiaries with valid color and termination codes) for multivariable breakage and \texttt{ATTACH\_POS} modeling; and (ii) KFG's \textbf{2026 web staging snapshot of 711 cord-level Excel workbooks} (\url{https://www.khipufieldguide.com/databook/excel_khipus/}; Excel write date \texttt{2026-09-08}, parsed directly from OpenXML with column-letter indexing, $0$ parse failures). Because KFG staging is a live web export rather than a versioned archival release, we archive the exact byte sizes and SHA-256 digests of all $711$ workbooks in \path{results/kfg711_workbooks_sha256.csv} to support reproducibility. Regarding out-of-sample (OOS) linkage versus \citet{contreras2026concordance}: the companion concordance study reconciles $611$ shared khipus against KFG's frozen 2024 release ($650$ rows), whereas matching the $711$ staging workbooks on \texttt{OKR\_NUM} (name or alias) alone identifies $617$ OKR-linked and $94$ unmatched workbooks, which are used in the OOS \texttt{KB} check. Full two-pass linkage (\texttt{OKR\_NUM} plus \texttt{INVESTIGATOR\_NUM}, recovering Dallas \texttt{QU} and alias workbooks) links $629$ workbooks and leaves $82$ strictly KFG-only. As documented in \citet{contreras2026concordance}, KFG's \texttt{Value} column combines vertical knot-height decoding with source-transcribed totals (as in \texttt{KH0586 p114}) and is therefore not a purely vertical decoder.

For the sequence sweep (\path{src/phase2g_kfg711_familywise_null.py}), each khipu's non-zero level-1 pendants are treated as a token sequence of decoded values. A khipu is eligible if it contains between $8$ and $600$ such tokens and at least $5$ rare non-round values ($\ge 11$ and not divisible by $10$). Across all $711$ workbooks, exactly $405$ khipus are eligible (exclusions: $\text{len} < 8 = 140$, $\text{len} > 600 = 0$, $\text{rare} < 5 = 166$, parse failures $= 0$).

\subsection{Symmetric Subsequence Sweep and Structured Familywise Null ($N = 1{,}000$)}
Among the $\binom{405}{2} = 81{,}810$ unordered pairs, we pre-filter to $9{,}114$ permutation-invariant candidate pairs sharing $\ge 6$ distinct rare values (with rare-multiset containment $\ge 0.30$ or $\ge 10$ distinct shared rare values). To avoid lag-bin asymmetry from integer floor division, the band-clustering seed filter (\texttt{band\_cluster\_pass}) is order-invariant: a pair passes if $\ge 7$ shared rare hits fall in any $5$-cord lag bin in forward or reversed orientation under either $(a,b)$ or $(b,a)$ ordering. Passing pairs are aligned with unrestricted-lag Smith--Waterman local alignment, a standard method for parallel-passage detection, with higher weight on rare tokens (match $= +5$ for rare values, $+2$ for common values; mismatch $= -2$; linear gap $= -2$), and filtered by $\text{exact\_rare} \ge 7$, $\text{exact\_pct} \ge 40\%$, and Pearson $r \ge 0.55$. A regression test (\path{tests/test_phase2g_observed_control.py}) verifies that the unpermuted observed control reproduces all $18$ canonical hits and key scores ($SW = 431, 226, 99, 75$).

To control sweep-wide multiplicity under realistic khipu periodicity, we calibrate observed scores against $N = 1{,}000$ structured column-and-block null corpora (\path{SeedSequence(20261204)}, plus an $N = 200$ standard shuffle pilot). In each structured replicate, every khipu's \texttt{CordGroups} are retained at full width \emph{including zeros}, cluster order is permuted, a single consistent column-slot permutation is applied across all clusters of that khipu, and zeros are filtered \emph{only after} permuting. This preserves repeating column marginals (such as repeated \texttt{222} or \texttt{100} columns) and cluster multisets while breaking cross-khipu row and column correspondence. For each observed hit, we report the upper-bound familywise error rate $p_{\mathrm{FWER}} \le (k + 1)/(N + 1)$ with exact Clopper--Pearson $95\%$ binomial confidence intervals against the filtered structured null (primary comparator, matching the observed filter) and the unfiltered structured null (secondary reference), alongside the corpus-level count test $P(n_{\mathrm{hits,filt}} \ge 18)$ and approximate band-specific false discovery rates (FDR). Non-independent multi-hit hubs (e.g., \texttt{KH0192}) are grouped into connected-component families, and provenance relations are classified from KFG workbook metadata with \texttt{same\_museum\_num} taking priority and Puruchuco/Purucucho/Huaquerones normalized to \texttt{intra\_site}.

\subsection{Multivariable Khipu Fixed-Effects, Wild Cluster Bootstrap, and Logit Models}
To reduce site, museum, humidity, and cataloger confounding in OKR v2.1.0 breakage (\texttt{TERMINATION == 'B'}), we estimate within-khipu fixed-effects linear probability models (\path{src/phase2d_mixed_effects_control.py}, \path{src/phase2d_sensitivity_and_clogit.py}) with Liang--Zeger khipu-clustered sandwich standard errors, controlling simultaneously for \texttt{is\_KB}, other dark tiers (\texttt{T4--T5}), normalized cord position (\texttt{pos\_norm}), cluster-edge flag, and khipu-edge flag (deliberately omitting cord length, which is a mediator or outcome of breakage). Because asymptotic clustered SEs are unreliable with few clusters (e.g., camelid $n = 17$ khipus), we compute null-imposed wild cluster bootstrap $p$-values and $95\%$ CIs (Rademacher weights, $B = 2{,}000$). Non-linear robustness is checked with exact Mantel--Haenszel stratified odds ratios across khipus and profiled Schur-complement khipu-FE logistic regression with clustered SEs. Sensitivity checks include deduplication (excluding $9$ known or putative duplicate and paired khipus), excluding \texttt{KH0469}/\texttt{KH0470}, and leave-one-khipu/site/cataloger-out (LOKO/LOSO/LOCO) audits. Subsidiary breakage (\texttt{M3}, $n = 12{,}979$, $401$ khipus) models relative attachment height (\texttt{attach\_pos\_rel}), \texttt{is\_KB}, \texttt{is\_dark\_other}, and \texttt{parent\_broken} under khipu fixed effects.

\section{Results}

\subsection{405-of-711 Sweep, Structured Null ($N = 1{,}000$), and Tier Classification}
Across the $405$ eligible KFG khipus, the symmetric sweep yields $18$ canonical hits grouped into $12$ connected-component families; of the $18$ hits, $8$ are inter-site, $7$ intra-site (after normalizing Puruchuco/Purucucho/Huaquerones), $1$ unknown-provenance (Paris--Lima), and $2$ priority \texttt{same\_museum\_num} pairs (\path{results/phase2g_kfg711_sweep_canonical_18.csv}). Across $9$ neighboring threshold combinations ($\text{exact\_rare} \ge 6/7/8$, $\text{exact\_pct} \ge 35/40/45$, $r \ge 0.50/0.55/0.60$), the hit set is stable ($14\text{--}19$ hits; invariant to \texttt{exact\_pct} and $r$), with Paris--Lima ($431$) and both Berlin halves ($226$, $99$) present in all $9$ settings.

Under the $N = 1{,}000$ structured column-and-block null (\path{results/phase2g_kfg711_familywise_null_structured_1000.csv}):
\begin{itemize}
  \item \textbf{Primary comparator (filtered \texttt{max\_sw}):} median $26.0$, $p_{95} = 57.0$, $p_{99} = 66.0$, absolute maximum $76$.
  \item \textbf{Secondary reference (unfiltered \texttt{max\_sw}):} median $29.0$, $p_{95} = 66.0$, $p_{99} = 82.0$, absolute maximum $94$.
  \item \textbf{Corpus-level test:} $P(n_{\mathrm{hits,filt}} \ge 18) \le 0.00100$ ($k = 0/1{,}000$, Clopper--Pearson $95\%$ CI $[0.00000, 0.00368]$; maximum null $n_{\mathrm{hits}} = 5$).
  \item \textbf{Approximate band FDR:} $\text{mean\_FP\_pairs} = 1.005$ per corpus, implying an overall expected FDR of about $5.6\%$ ($1.005/18$), about $10.0\%$ for the band $SW < 80$, about $0.9$ expected false positives among the $7$ Tier~C hits ($SW \le 53$; $\approx 13\%$), and about $0.001$ expected false positives for $SW \ge 75$ (a post-hoc cutoff). Because per-pair $SW$ values within each null replicate were not saved, band FDRs are approximate.
\end{itemize}

Table~\ref{tab:tiers} partitions the $18$ hits into three tiers. Tier~A ($\#1\text{--}\#7$, $5$ families) passes $p_{\mathrm{FWER}} \le 0.002$ against both filtered and unfiltered structured nulls. KFG workbook metadata show that $\#5$ (\texttt{F02}: \path{KH0049/AS038} $\leftrightarrow$ \path{KH0362/UR122}, $SW = 101$) is a published positive control \citep{thompson2024numerical} that the sweep recovered without the pair being pre-specified; this demonstrates sensitivity rather than new evidence. \texttt{F01} ($\#4, \#7, \#9$, Puruchuco/Huaquerones, $r = 1.0$) and \texttt{F09} ($\#3$, Inkawasi \texttt{KH0503} $\leftrightarrow$ \texttt{KH0491}) are possible duplicates or archive-paired controls already present in Phase~2A deduplication lists. Setting these controls aside leaves two Tier~A candidate families not flagged as duplicates: \texttt{F03} (Paris--Lima) and \texttt{F06} (Berlin). Tier~B ($\#8\text{--}\#11$) passes only the filtered null ($p \le 0.002$ vs.\ $0.0099\text{--}0.022$ unfiltered) and consists of known same-museum or archive controls. Tier~C ($\#12\text{--}\#18$), including short Berlin--Basel \texttt{IVc.366.03} matches ($\#13, \#14, \#16, \#17$ in \texttt{F05}) and $\#18$ at the filter floor ($SW = 25$), is not significant ($p = 0.085\text{--}0.635$).

\begin{table}[t]
  \centering
  \caption{\textbf{Canonical 18 hits from the 405-of-711 eligible KFG sweep calibrated against $N = 1{,}000$ structured column-and-block null corpora.} Upper bounds $p_{\mathrm{FWER}} \le (k+1)/1001$; for $k=0$, Clopper--Pearson $95\%$ CI $= [0.00000, 0.00368]$. \texttt{same\_museum\_num} takes priority in relation labels.}
  \label{tab:tiers}
  \footnotesize
  \setlength{\tabcolsep}{3.5pt}
  \resizebox{\linewidth}{!}{%
  \begin{tabular}{rlllrrll}
    \toprule
    \# & Pair & Relation & Fam. & SW & $p_{\mathrm{filt}}$ & $p_{\mathrm{all}}$ & Status / Workbook Metadata Note \\
    \midrule
    \multicolumn{8}{l}{\textit{Tier A ($p \le 0.002$ in both filtered and unfiltered structured nulls; 5 families)}} \\
    1 & \texttt{KH0097}$\leftrightarrow$\texttt{KH0586} & unknown & \texttt{F03} & 431 & $\le 0.001$ & $\le 0.001$ & \textbf{Candidate paired khipus} (Paris--Lima; archival check pending) \\
    2 & \texttt{KH0192}$\leftrightarrow$\texttt{KH0470} & inter-site & \texttt{F06} & 226 & $\le 0.001$ & $\le 0.001$ & \textbf{Candidate paired set Part 1} (Berlin; museum check pending) \\
    3 & \texttt{KH0503}$\leftrightarrow$\texttt{KH0491} & intra-site & \texttt{F09} & 157 & $\le 0.001$ & $\le 0.001$ & Possible duplicate / Inkawasi control (unverified; in 2A dedup) \\
    4 & \texttt{KH0305}$\leftrightarrow$\texttt{CM009} & intra-site & \texttt{F01} & 122 & $\le 0.001$ & $\le 0.001$ & Possible duplicate / Puruchuco control ($r=1.0$, unverified) \\
    5 & \texttt{KH0049}$\leftrightarrow$\texttt{KH0362} & inter-site & \texttt{F02} & 101 & $\le 0.001$ & $\le 0.001$ & \textbf{Known published control} \citep{thompson2024numerical} \\
    6 & \texttt{KH0192}$\leftrightarrow$\texttt{KH0469} & inter-site & \texttt{F06} & 99 & $\le 0.001$ & $\le 0.001$ & \textbf{Candidate paired set Part 3} (Berlin; museum check pending) \\
    7 & \texttt{KH0305}$\leftrightarrow$\texttt{KH0301} & intra-site & \texttt{F01} & 93 & $\le 0.001$ & $\le 0.002$ & Possible duplicate / Puruchuco control ($r=1.0$, unverified) \\
    \midrule
    \multicolumn{8}{l}{\textit{Tier B ($p \le 0.002$ filtered only; $p = 0.0099\text{--}0.022$ unfiltered)}} \\
    8 & \texttt{KH0473}$\leftrightarrow$\texttt{KH0121} & same mus.\ no. & \texttt{F04} & 85 & $\le 0.001$ & $\le 0.0099$ & Known catalog duplicate (Berlin \texttt{VA66834}) \\
    9 & \texttt{CM009}$\leftrightarrow$\texttt{KH0301} & intra-site & \texttt{F01} & 77 & $\le 0.001$ & $\le 0.021$ & Possible duplicate / Puruchuco control ($r=1.0$, unverified) \\
    10 & \texttt{KH0285}$\leftrightarrow$\texttt{KH0284} & same mus.\ no. & \texttt{F07} & 76 & $\le 0.002$ & $\le 0.022$ & Same museum lot (BCRP Lima \texttt{ATE 3517}) \\
    11 & \texttt{KH0514}$\leftrightarrow$\texttt{KH0502} & intra-site & \texttt{F11} & 75 & $\le 0.002$ & $\le 0.022$ & Known Inkawasi control (\texttt{UR275}$\leftrightarrow$\texttt{UR266}) \\
    \midrule
    \multicolumn{8}{l}{\textit{Tier C (non-significant; expected FP $\approx 0.9$ across 7 hits, FDR $\approx 13\%$)}} \\
    12--18 & see CSV & mixed & \texttt{F08,05,10,12} & 25--53 & 0.085--0.635 & 0.144--0.932 & Includes Berlin--Basel \texttt{F05} ($\#13,14,16,17$); $\#18$ uninterpreted \\
    \bottomrule
  \end{tabular}%
  }
\end{table}

\subsection{Case Study 1: Putative Berlin Paired Set (\texttt{F06}: \texttt{KH0192} $\leftrightarrow$ \texttt{KH0470} + \texttt{KH0469})}
The Berlin family \texttt{F06} is the only multi-source split-ledger hub in OKR v2.1.0 and KFG. The master \texttt{KH0192} (\path{AS175/UR1175}, Ethnologisches Museum Berlin \texttt{V~A~42518}, Pachac{\'a}mac, $45$ five-cord groups; documented as cotton, $90 \times 83\text{ cm}$, Gretzer collection 1906/1907 on \path{recherche.smb.museum}) aligns in Part~1 (Groups 1--21) with cotton \texttt{KH0470} (\texttt{UR233}, \texttt{V~A~63038(B)}, Huacho; $88/104 = 84.6\%$ exact cells, $r = 0.9823$, $SW = 226$, $p_{\mathrm{FWER}} \le 0.0010$) and in Part~3 (Groups 25--45) with cotton \texttt{KH0469} (\texttt{UR232}, \texttt{V~A~63038(A)}, Huacho; $73/105 = 69.5\%$ exact cells, $r = 0.9446$, $SW = 99$, $p_{\mathrm{FWER}} \le 0.0010$). Part~2 (Groups 22--24, an internal Part-3 column-sum bridge) is absent from lot \texttt{V~A~63038}.

Cord-by-cord auditing (\path{src/phase2c_berlin_dividers.py}) shows two structural regularities across all three cotton specimens: (i) subsidiaries are restricted to the first slots (\texttt{KH0192}: $114$ subsidiaries on Slots 1--2, $0/134$ on Slots 3--5; \texttt{KH0470}: $18$ on Slots 1--2, $0/79$ on Slots 3--6; \texttt{KH0469}: $9$ on Slot 1, $0/104$ on Slots 2--6); and (ii) unknotted dark-brown (\texttt{KB}) divider cords are inserted, expanding $5$-cord clusters into $6$-cord clusters. In \texttt{KH0469} Slot~4, $21/21$ dividers are unknotted (\texttt{val = 0}) and colored \texttt{KB:MB}/\texttt{KB:AB}, with $19/21$ ($90.5\%$) broken (mean $13.1\text{ cm}$ vs.\ $42.7\text{--}64.4\text{ cm}$ in other slots) while both intact cords remain unknotted. In \texttt{KH0470} Slot~3 (merging three space-split OKR clusters into $21$ six-cord blocks), $21/21$ are unknotted, and the first three blocks---the only three \texttt{KB:MB}/\texttt{KB:AB} cords in that column---are the only three broken cords before the column transitions to intact lighter \texttt{KB:AB:W}/\texttt{LG:AB} dividers. A localized $+10/+20$ shift in Groups 1--6 Slot~4 remains unresolved pending physical or photographic inspection; an archival inquiry to the Ethnologisches Museum Berlin about \texttt{V~A~63038} is pending.

\subsection{Case Study 2: Paris--Lima Paired Khipus (\texttt{F03}: \texttt{KH0097} $\leftrightarrow$ \texttt{KH0586})}
Ranked $\#1$ overall ($SW = 431$, $5.7\times$ the structured filtered maximum, $p_{\mathrm{FWER}} \le 0.0010$, $\text{exact\_rare} = 95$, raw sweep $122/143 = 85.3\%$, $r = 0.9284$), \texttt{KH0097} (\path{AS084/UR1084}) and \texttt{KH0586} (\texttt{HP055}) were audited against five primary and secondary records: (1) Musée du Quai Branly catalog sheet and photograph (\texttt{71.1930.19.470}, formerly Musée de l'Homme \texttt{30.19.470}, cotton, $118 \times 82\text{ cm}$, bequeathed by Louis Capitan, entered 1930, Peru unspecified; $319$ pendants, $116\text{ cm}$ primary cord, mixed $58\text{ R}/240\text{ V}$ attachments, $S$-direction long knots); (2) \citet[pp.~594--611, Table~1]{ascher1978databook}; (3) \citet{pereyra2011mnaahp} photograph of \texttt{MNAAHP 29934} (Lima, cotton, $189$ pendants, $112\text{ cm}$ primary cord, $100\%\text{ R}$, $Z$-direction long knots); (4) \citet{pereyra2011mnaahp} printed cord table (cords 96--126); and (5) \citet[p.~13]{thompson2025ascher}.

These records argue against a catalog duplicate (two physically distinct museum objects on two continents with different cord counts, attachment and knot conventions, and preservation states) while documenting a close structural correspondence. We use the neutral term ``paired'' pending evidence of directionality.
\begin{itemize}
  \item \textbf{Intact-in-both match rate (excluding mutual reconstruction to avoid circularity).} All $15$ groups of \texttt{KH0586} (\texttt{p1--p189}) align one-to-one with Part~1 (Groups 1--15, \texttt{p1--p186}, immediately preceding marker \texttt{M1}) of \texttt{AS084}, reproducing both internal structural shifts noted by Ascher (after Group~5 and Group~12). Across cords intact in both specimens, exact agreement is $129/140$ ($92.1\%$) before correction and $130/140$ ($92.9\%$) after a post-hoc correction for an apparent printed decimal-register typo in \citet{pereyra2011mnaahp}: \texttt{p114} (\texttt{1s(3,0/Z), 8s(12,5/Z), 7L(21,0/Z)}) is printed as $187$, whereas the first pendant of the next group, \texttt{p126} (\texttt{1s(3,0/Z), 8s(12,0/Z), 7L(20,5/Z)}), is printed as $1{,}087$ at identical knot heights, which would bring \texttt{p114} into exact agreement with \texttt{AS084 p112} $= 1{,}087$. As shown in \citet{contreras2026concordance}, KFG's \texttt{Value} $= 187$ on \texttt{p114} was transcribed from the printed total (annotating \texttt{1S(3.0,Z),100}) rather than produced by a purely vertical decoder, so KFG's \texttt{Value} column inherits printed register errors. The remaining differences (\texttt{p102} $= 78$ vs.\ $1{,}078$; \texttt{p107} $= 122$ vs.\ $222$; $65$ vs.\ $55$; $456$ vs.\ $450$) are consistent with independent recording by Pereyra rather than copying from Ascher.
  \item \textbf{Unused primary-cord tail and separate damage correspondence.} Pereyra's photograph of \texttt{MNAAHP 29934} shows a $\sim 55\text{ cm}$ bare, unused primary-cord tail ($57.0\text{--}112.0\text{ cm}$), matching the span occupied by Part~2 ($67.5\text{--}116.0\text{ cm}$) on \texttt{AS084}'s $116\text{ cm}$ primary cord. Separately from the intact match rate, broken or missing slots show mutual correspondence: \texttt{KH0586} carries intact $222$ cords at every darkened missing Position-7 space hypothesized by Ascher (Observation~2, p.~609), places explicit unknotted white $0$ cords in Position~3 for Groups 6--12 (omitted in \texttt{AS084}), reconstructs broken \texttt{AS084 p75} as $432$, and aligns with three of the four internal \texttt{AS084} listing-versus-table discrepancies flagged by \citet[p.~13]{thompson2025ascher} (\texttt{p68} $= 222$, \texttt{p94} $= 32$, \texttt{p180} $= 22$). \texttt{HP055} is not mentioned in that errata, although Pereyra (2011) is cited elsewhere in it (e.g., \path{AS047/HP035}, p.~8). Direct museum acquisition checks (Capitan 1930; MNAAHP \texttt{29934}) and confirmation from K.~Thompson remain pending.
\end{itemize}

\subsection{Corpus-Wide Dark-Dye (\texttt{KB}) Breakage, Zero Censoring, and Null \texttt{ATTACH\_POS} Effect}
Across all $36{,}992$ OKR v2.1.0 level-1 pendants, \texttt{KB} ranks first in breakage ($37.74\%$, $n = 1{,}868$) against white \texttt{W} ($12.59\%$, $n = 10{,}764$), with breakage rising across OKR darkness tiers (T1 $12.59\%$ $\to$ T2 $17.20\%$ $\to$ T3 $17.97\%$ $\to$ T4 $26.08\%$). Table~\ref{tab:fe_kb} summarizes the multivariable khipu fixed-effects, wild cluster bootstrap, non-linear logit, and sensitivity analyses:
\begin{itemize}
  \item \textbf{Within-khipu \texttt{KB} breakage excess.} Khipu fixed effects absorb site, museum, humidity, and cataloger. Controlling for \texttt{pos\_norm} ($p = 0.40$), \texttt{is\_cluster\_edge} ($p = 0.55$), and \texttt{is\_khipu\_edge} ($+3.13\text{ pp}$, $p = 0.0049$), \texttt{is\_KB} raises breakage probability by $+24.35\text{ pp}$ ($SE = 2.78\text{ pp}$, $Z = +8.77$, $p = 1.72 \times 10^{-18}$; wild cluster bootstrap $95\%$ CI $[+18.94, +29.73]\text{ pp}$, $p_{\mathrm{WCB}} \le 0.0005$, the $1/(B+1)$ floor for $B = 2{,}000$). The estimate is stable under deduplication ($+23.65\text{ pp}$), excluding \texttt{KH0469}/\texttt{KH0470} ($+23.47\text{ pp}$), exact Mantel--Haenszel ($\mathrm{OR}_{\mathrm{MH}} = 5.25$, $95\%$ CI $[4.57, 6.03]$), khipu-FE logit ($\mathrm{OR} = 6.16$, $[4.49, 8.44]$), and leave-one-khipu/site/cataloger-out analyses (LOKO $+23.47\text{--}25.21\text{ pp}$; LOSO $+19.90\text{--}29.66\text{ pp}$; LOCO $+17.60\text{--}29.50\text{ pp}$; excluding \texttt{tania} $+23.43\text{ pp}$, $p = 2.22 \times 10^{-16}$).
  \item \textbf{Fiber stratification and OOS consistency.} The effect is clear in cotton (\texttt{CN}: $+21.73\text{ pp}$, $p_{\mathrm{WCB}} \le 0.0005$; $\mathrm{OR}_{\mathrm{MH}} = 5.03$). Camelid fiber (\texttt{CL}, $n = 17$ khipus with $\ge 2$ valid pendants) yields $+4.60\text{ pp}$ (WCB $95\%$ CI $[-1.43, +10.50]\text{ pp}$, $p_{\mathrm{WCB}} = 0.550$; $\mathrm{OR}_{\mathrm{MH}} = 1.70$, $p = 0.308$); this estimate is underpowered and distinguishable neither from zero nor from the cotton effect (pooled Site+Cataloger FE logit interaction $\texttt{KB} \times \text{cotton}$: $\mathrm{OR} = 3.78$, $p = 0.105$). On the $94$ \texttt{OKR\_NUM}-unmatched KFG staging khipus, raw \texttt{KB} breakage is also elevated ($26.4\%$ vs.\ $16.0\%$ for \texttt{W}).
  \item \textbf{Zero-value censoring and null \texttt{ATTACH\_POS} effect.} Within-khipu paired dark (\texttt{T4--T5}) versus light (\texttt{T1--T2}) cords ($219$ khipus) show a $+11.60\text{ pp}$ excess of \texttt{val = 0} ($p = 3.18 \times 10^{-9}$) that falls to $+2.45\text{ pp}$ ($p = 0.076$) when restricted to intact cords. For level-2 subsidiaries (\texttt{M3}, $n = 12{,}979$, $401$ khipus), relative attachment height shows no breakage protection (\texttt{attach\_pos\_rel} $= -0.48\text{ pp}$, $SE = 3.70\text{ pp}$, $p = 0.897$), whereas \texttt{is\_KB} ($+23.89\text{ pp}$, $p = 2.46 \times 10^{-13}$) and \texttt{parent\_broken} ($+14.79\text{ pp}$, $p = 7.37 \times 10^{-17}$) account for most of the signal.
\end{itemize}

\begin{table}[t]
  \centering
  \caption{\textbf{Multivariable khipu fixed-effects, wild cluster bootstrap ($B = 2{,}000$; floor $p_{\mathrm{WCB}} \le 0.0005$), non-linear logit, and sensitivity controls for \texttt{KB} dark-dye breakage and subsidiary \texttt{ATTACH\_POS} in OKR v2.1.0.} Note: $2$ single-pendant singleton khipus are dropped from the $36{,}992$-pendant ($600$-khipu) sample in fixed-effects models ($n = 36{,}990$, $598$ khipus).}
  \label{tab:fe_kb}
  \footnotesize
  \setlength{\tabcolsep}{4pt}
  \resizebox{\linewidth}{!}{%
  \begin{tabular}{lrrlll}
    \toprule
    Model / Robustness Check & Cords ($n$) & Khipus & Estimate & $95\%$ CI / Range & $p$-value \\
    \midrule
    M2a: Khipu-FE LPM (All L1, WCB) & 36,990 & 598 & $+24.35\text{ pp}$ & $[+18.94, +29.73]\text{ pp}$ & $p_{\mathrm{WCB}} \le 0.0005$ \\
    M2b: Khipu-FE LPM (Cotton \texttt{CN}, WCB) & 19,849 & 279 & $+21.73\text{ pp}$ & $[+15.92, +27.57]\text{ pp}$ & $p_{\mathrm{WCB}} \le 0.0005$ \\
    M2c: Khipu-FE LPM (Camelid \texttt{CL}, WCB) & 751 & 17 & $+4.60\text{ pp}$ & $[-1.43, +10.50]\text{ pp}$ & $p_{\mathrm{WCB}} = 0.550$ \\
    Deduplicated (excl.\ 9 paired/dup.) & 36,398 & 589 & $+23.65\text{ pp}$ & $SE = 2.71\text{ pp}$ & $p < 10^{-17}$ \\
    Excluding \texttt{KH0469}/\texttt{KH0470} & 36,739 & 596 & $+23.47\text{ pp}$ & $SE = 2.68\text{ pp}$ & $p < 10^{-17}$ \\
    Exact Mantel--Haenszel (All / Dedup.) & 18,150 & 173 & $\mathrm{OR} = 5.25$ & $[4.57, 6.03]$ (dedup.\ $5.01$) & $p < 10^{-17}$ \\
    Khipu-FE Logit (All / Dedup.) & 32,499 & 420 & $\mathrm{OR} = 6.16$ & $[4.49, 8.44]$ (dedup.\ $5.78$) & $p < 10^{-17}$ \\
    Sensitivity LOKO / LOSO / LOCO & 36,990 & 197/40/9 & \multicolumn{2}{l}{$+23.47\text{--}25.21$ / $+19.90\text{--}29.66$ / $+17.60\text{--}29.50\text{ pp}$} & $\max p = 4.71 \times 10^{-10}$ \\
    \midrule
    M3: Subsidiaries \texttt{attach\_pos\_rel} & 12,979 & 401 & $-0.48\text{ pp}$ & $SE = 3.70\text{ pp}$ & $p = 0.897$ (null) \\
    M3: Subsidiaries \texttt{is\_KB} / \texttt{parent\_broken} & 12,979 & 401 & $+23.89$ / $+14.79\text{ pp}$ & $SE = 3.26$ / $1.77\text{ pp}$ & $2.46\times 10^{-13}$ / $7.37\times 10^{-17}$ \\
    \bottomrule
  \end{tabular}%
  }
\end{table}

\section{Discussion and Limitations}

Read together, the two exploratory results illustrate how sequence-level calibration and damage-aware corpus auditing complement each other. First, calibrating the unrestricted-lag sweep against $N = 1{,}000$ column-and-block null corpora separates inter-museum correspondences that stand clear of the null (Berlin \texttt{F06}, Paris--Lima \texttt{F03}, and the published Lima--G{\"o}teborg control \texttt{F02}) from short, non-significant matches (Tier~C, including Berlin--Basel \texttt{F05}), and it isolates duplicate-suspect archive families (\texttt{F01}, \texttt{F09}). Where such pairs hold up, they supply parallel passages: the same numerical content recorded on different objects with different surface conventions (for example, inserted \texttt{KB} dividers or restricted subsidiary slots in the Berlin set), which is useful material for studying how the notation is realized in practice. Second, the corpus-wide $+24.35\text{ pp}$ \texttt{KB} breakage excess is consistent with both the selective fracturing of unknotted \texttt{KB} dividers in \texttt{KH0469}/\texttt{KH0470} and the inflation of raw \texttt{val = 0} counts on dark cords through material knot loss. For corpus construction, this suggests encoding broken dark cords as missing tokens rather than as zeros.

We note five limitations. (1) \textbf{Exploratory scope:} all analyses were conducted post hoc and require archival follow-up. (2) \textbf{Reverse causality in \texttt{KB} breakage:} visually darker cords may partly reflect post-depositional staining or oxidation of already degraded fibers; the observational OKR/KFG data are \emph{consistent with} iron-mordant hydrolysis \citep{milillo2023heritage} but cannot establish dye chemistry without pXRF/FTIR testing. (3) \textbf{Pending museum verification:} Ethnologisches Museum Berlin records for \texttt{V~A~63038}, acquisition records for Quai Branly \texttt{71.1930.19.470} and \texttt{MNAAHP 29934}, and confirmation of \texttt{F01}/\texttt{F09} duplicate status remain pending. (4) \textbf{Approximate band FDR:} exact band-specific FDRs would require storing per-pair $SW$ scores within each structured null replicate in a future re-run. (5) \textbf{Linguistic framing:} terms such as token, parallel passage, and lacuna are used as methodological analogies; the analyses concern numerical and structural regularities and make no claim that khipus encode spoken language.

\section*{Data and Code Availability}
All analysis scripts, regression tests (\path{tests/test_phase2g_observed_control.py}), derived result tables, the structured-null run manifest (\path{results/phase2g_kfg711_null_manifest_structured_1000.json}), and the SHA-256 workbook manifest for the $711$ KFG staging files (\path{results/kfg711_workbooks_sha256.csv}) are archived at \url{https://github.com/Disentangle-Lab/khipu-semantic-alignment} (release \texttt{v1.0.9}; Zenodo Concept DOI: \url{https://doi.org/10.5281/zenodo.24610674}). Primary khipu records are publicly available from the Open Khipu Repository v2.1.0 (\url{https://doi.org/10.5281/zenodo.18025748}) and the Khipu Field Guide (\url{https://www.khipufieldguide.com/}).

\section*{Acknowledgments}
We thank the Open Khipu Repository contributors and Ashok Khosla for maintaining OKR v2.1.0 and the Khipu Field Guide workbooks, and Karen M.\ Thompson for open bibliographic and errata resources (\url{https://doi.org/10.26188/25661322}, \url{https://doi.org/10.26188/30526775}) and for pointing out the recurring empty/broken cord per cluster in Berlin lot \texttt{V~A~63038}. We also acknowledge the foundational published khipu catalogs of Marcia and Robert Ascher and Hugo Pereyra S{\'a}nchez, Alejo Rojas Leiva, and Maritza Tovar Prado. This work received no external funding; the author declares no competing interests.

\end{document}